\documentclass{article}

\usepackage[main, preprint]{neurips_2026}
\usepackage{enumitem}
\usepackage{amsmath}
\usepackage{bm}
\usepackage{mathtools}
\usepackage{dsfont}
\usepackage{wrapfig}

\usepackage[utf8]{inputenc} % allow utf-8 input
\usepackage[T1]{fontenc}    % use 8-bit T1 fonts
\usepackage{hyperref}       % hyperlinks
\usepackage{url}            % simple URL typesetting
\usepackage{booktabs}       % professional-quality tables
\usepackage{amsfonts}       % blackboard math symbols
\usepackage{nicefrac}       % compact symbols for 1/2, etc.
\usepackage[expansion=false]{microtype} 
\usepackage{xcolor}         % colors
\usepackage{multirow}
\usepackage{graphicx}
\usepackage{amssymb}   % for \checkmark
\usepackage[scaled]{inconsolata}
\newcommand{\cm}{\checkmark}
\usepackage{pifont}

\usepackage{natbib}

\usepackage[expansion=false]{microtype}
\usepackage{tcolorbox}
\tcbuselibrary{skins,breakable}
\usepackage{enumitem}
\usepackage{amssymb}
\usepackage{caption}

\title{Multimodal AI Detection In Two Words}

\author{%
  Daniel Fein\textsuperscript{1} \quad
  Arpita Singhal\textsuperscript{1} \quad
  Maneesh Agrawala\textsuperscript{1} \quad
  Maty Bohacek\textsuperscript{1} \\[4pt]
  \textsuperscript{1}Stanford University
}

\begin{document}

\maketitle

\begin{abstract}
AI-generated text, images, audio, and video are now ubiquitous and difficult for humans to reliably identify, making automated detection a practical necessity. Existing detectors are, however, largely unimodal and their predictions are not faithfully explainable.
We propose a unified method that addresses both of these issues by extending \emph{neologism learning} from steering of text generation to multimodal classification. We add two tokens, \texttt{<REAL>} and \texttt{<AIGEN>}, to the vocabulary of an otherwise-frozen multimodal LLM (MLLM) and train only their embedding rows (less than $0.001\%$ of the backbone), making the model's next-token distribution encode the real vs. AI-generated prediction.
Because all modalities exist in a shared input embedding space, the same token pair may apply across text, image, audio, and video without the need for modality-specific heads. We show that configurations trained on only some of these modalities do, in fact, transfer to held-out modalities.
The trained tokens further admit natural-language descriptions of what \texttt{<REAL>} and \texttt{<AIGEN>} have come to mean, without explicit supervision; we validate their causal faithfulness via plug-in evaluation.
Across text, audio, image, and video benchmarks, our method matches or exceeds modality-specific detectors and outperforms MLLM-based explainable detectors, despite training orders of magnitude fewer parameters without human-annotated explanations. Code, weights, and data are available at \url{https://neologism-detection.github.io/}.
\end{abstract}
\section{Introduction}
\label{sec:intro}

Generative AI for text, images, video, and audio now produces synthetic content that is both ubiquitous and difficult to identify~\citep{liu2024evolving, cao2025practical, livernoche2025openfake, dolezal2026impact}, enabling misinformation~\citep{chandra2025deepfake, livernoche2025openfake}, identity fraud~\citep{khalid2021fakeavceleb}, non-consensual imagery, fabricated evidence, and academic dishonesty~\citep{cao2025practical}. Humans are already incapable of reliably distinguishing real from AI-generated content~\citep{cooke2024good, barrington2025people}, and the gap may widen as AI's generation capability improves.

As journalists, educators, and courts increasingly turn to automated detectors to fill this gap, a binary prediction often is not sufficient, since their decisions require verifiable evidence (in the language of machine learning, explainability). Some traditional computer vision explanation techniques~\citep{selvaraju2017grad, tsigos2024towards} can highlight regions of interest but generally cannot explain what is wrong with them~\citep{zhang2024common}. The community has thus moved toward natural-language explanations~\citep{zhang2024common, li2025fakebench, liu2024forgerygpt, xu2024fakeshield, huang2025sida, hondru2026exddv, tariq2025prediction, yang2025explainable}, but these rely on human-annotated explanations, which may not reflect what the detector actually learned. Furthermore, this supervision becomes increasingly unreliable as human ability to spot AI content degrades.

\paragraph{AI detection is mostly fragmented along modality lines.} Most AI detection methods operate on a single modality, with separate datasets and pipelines for images~\citep{ojha2023towards, khan2024clipping, cozzolino2024raising, pellegrini2025ai, chandra2025deepfake}, video~\citep{bohacek2024human}, audio, or text. Existing multimodal methods are almost exclusively \emph{audio-visual}, based on inconsistencies between audio and face video~\citep{khalid2021fakeavceleb, ilyas2023avfakenet, yang2023avoid, wang2025erf, bohacek2024lost, bohacek2022protecting, barrington2024deepspeak, agarwal2020detecting}.

\begin{figure}[t]
  \centering
  \includegraphics[width=\linewidth]{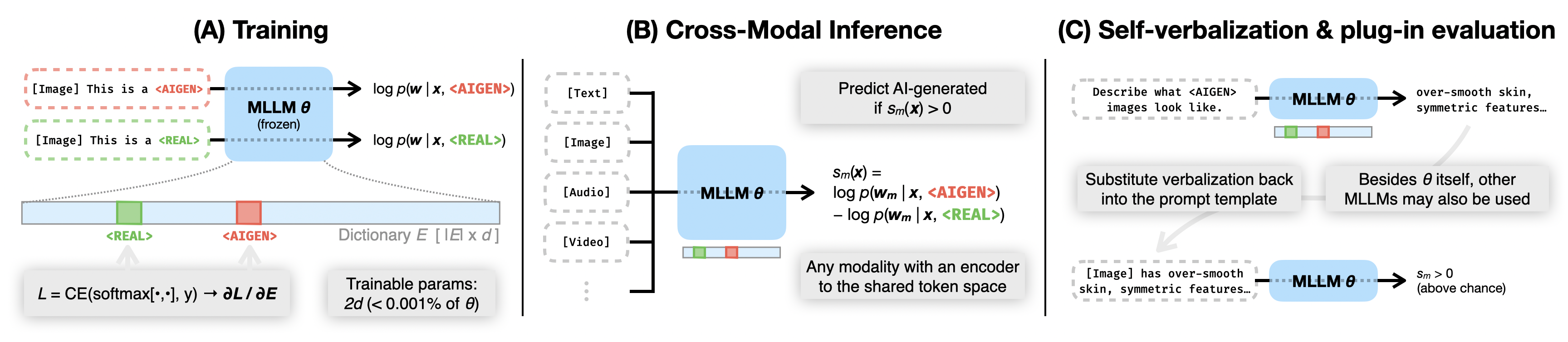}
  \caption{\textbf{Method overview.}
  \textbf{(A) Training.} We add tokens \texttt{<REAL>} and \texttt{<AIGEN>} to a frozen MLLM $\theta$ and pair each with input $x$ in contrastive prompts; only the two corresponding rows of $E$ get updated based on log-prob cross-entropy of a fixed continuation $w$.  
  \textbf{(B) Cross-modal inference.} These two rows define a modality-agnostic detector $s_m(x) = \log p(w_m \mid x, \texttt{<AIGEN>}) - \log p(w_m \mid x, \texttt{<REAL>})$, predicting AI-generated when $s_m(x) > 0$.
  \textbf{(C) Self-verbalization \& plug-in evaluation.} We prompt $\theta$ to describe each token in natural language (top); plug-in evaluation substitutes the description into the prompt and rescores (bottom), with above-chance $s_m$ indicating faithfulness.}
  \label{fig:method_overview}
\end{figure}

\paragraph{Recent work has begun adapting vision-language models (VLMs) and multimodal LLMs (MLLMs) to AI detection.} Zero-shot prompting of frontier MLLMs underperforms task-specific detectors~\citep{jia2024can, shi2025shield, ojha2023towards, khan2024clipping, cozzolino2024raising}. MLLM-based explainable detectors~\citep{zhang2024common, li2025fakebench, liu2024forgerygpt, xu2024fakeshield, huang2025sida, hondru2026exddv} have so far been trained exclusively on human-annotated rationales, so their explanations need not reflect what the detector itself has learned. The closest cross-modality analog to our method~\citep{huang2025ru} applies a shared encoder~\citep{girdhar2023imagebind, zhu2023languagebind} to text, image, and voice but still requires per-modality heads without explanations. \citet{wen2025busterx++} cover image and video only and \citet{li2025unimark} cover only watermarking. To our knowledge, no prior work detects AI-generated content across modalities with a single decision representation or provides natural-language explanations without explicit supervision.

\paragraph{This work.} We address both the modality fragmentation and supervision problems by extending \emph{neologism learning}~\citep{hewitt2025we, hewitt2025neologism, park2025neologism}, a parameter-efficient technique that introduces new tokens into a frozen LM, from steering of text generation to multimodal classification. As illustrated in Fig.~\ref{fig:method_overview}, we add two tokens, \texttt{<REAL>} and \texttt{<AIGEN>}, to an MLLM's vocabulary and train only their embedding rows, so that the model assigns higher probability to a designated continuation depending on whether the context is real or AI-generated. Our contributions are as follows:

\begin{itemize}[leftmargin=14pt, itemsep=2pt, topsep=2pt, parsep=2pt, partopsep=2pt]

    \item \textbf{A unified and efficient method for AI-generated content detection across modalities (Sec.~\ref{sec:method}).} We train a single pair of token embeddings in a frozen MLLM ($\sim2\,d$ parameters, $<0.001\%$ of the backbone) to discriminate AI-generated from human-produced content. The model hence needs no modality-specific heads and applies the same representation across all input modalities.

    \item \textbf{Competitive detection (Sec.~\ref{subsec:results_main}) and measurable cross-modal transfer (Sec.~\ref{subsec:results_cross-modal}) performance through a shared embedding.} While training orders of magnitude fewer parameters, our approach is competitive with unimodal embedding- and MLLM-based detectors on standard benchmarks. Training on a subset of modalities also transfers to held-out modalities at test time.

    \item \textbf{Faithful natural-language explanations without explicit supervision (Sec.~\ref{subsec:results_qualitative}).} We elicit free-form self-verbalizations of \texttt{<AIGEN>} and \texttt{<REAL>}; unlike prior explainable detectors, our model does not require explanation supervision at training time, avoiding known faithfulness issues of such approaches. We validate this using \emph{plug-in evaluation}~\citep{hewitt2025neologism}, replacing the token with its verbalization and comparing performance.
\end{itemize}
\section{Preliminaries: Neologism Learning and Self-Verbalization}
\label{sec:prelim}

We extend neologism learning~\citep{hewitt2025we, hewitt2025neologism} to multimodal classification. Below, we briefly review the framework and its self-verbalization mechanism.

\paragraph{Notation.} Let $\mathcal{M}_\theta$ denote a pretrained (possibly multimodal) LM with parameters $\theta$, vocabulary $\mathcal{V}$, and input embedding matrix $\bm{E} \in \mathbb{R}^{d \times |\mathcal{V}|}$, where row $\bm{E}_v \in \mathbb{R}^d$ embeds token $v$. Given an input sequence $\bm{x}_{<t}$, the model outputs a next-token distribution $p_\theta(\cdot \mid \bm{x}_{<t}) \in \Delta^{|\mathcal{V}|}$. Modality-specific encoders project image patches, audio frames, and video frames into the same $d$-dimensional space as $\bm{E}$~\citep{girdhar2023imagebind, zhu2023languagebind, grattafiori2024llama, gemma4techreport2026, gemma4modelcard2026}.

\paragraph{Neologism learning.} Extending \citet{hewitt2025we, hewitt2025neologism}, a new token $c \notin \mathcal{V}$ is introduced to the vocabulary, $\mathcal{V}' = \mathcal{V} \cup \{c\}$, with a corresponding embedding row $\bm{E}_c \in \mathbb{R}^d$. Keeping $\theta$ frozen, we update only $\bm{E}_c \in \mathbb{R}^d$ via gradient descent on a behavioral loss over input-output examples of the target concept. As a result, the trained $\bm{E}_c$ encodes the concept as a single direction in  $\theta$'s input embedding space, requiring only $d$ learned parameters~\citep{park2025neologism}.

\paragraph{Self-verbalization.} Because $\theta$ remains frozen, $\mathcal{M}_\theta$ can directly describe what $c$ has learned to represent~\citep{hewitt2025neologism}. Passing $c$ inside a prompt such as \emph{``List five synonyms for $c$''} or \emph{``Describe what $c$ responses are characterized by''} yields a natural-language completion. As $\bm{E}_c$ exists alongside existing vocabulary embeddings, the decoder treats it like any other token. While avoiding the bias of human-written explanations, these verbalizations are not guaranteed to be faithful. To account for this, \citet{hewitt2025neologism} propose \emph{plug-in evaluation}, where $c$ is replaced with its verbalization in the original inference prompt to check whether it steers the model in a similar, desired direction.
\section{Method}
\label{sec:method}

We extend neologism learning from steering text generation to multimodal binary classification. As illustrated in Fig.~\ref{fig:method_overview}, we add two tokens, \texttt{<REAL>} and \texttt{<AIGEN>}, to a frozen MLLM's vocabulary and train their embedding rows $(\bm{E}_\texttt{<REAL>}, \bm{E}_\texttt{<AIGEN>}) \in \mathbb{R}^{2d}$, so that the model's next-token distribution discriminates between AI-generated and human-produced content.

%%%%%%%%%%%%%
\subsection{Detection via Token-Pair Log-Probability Comparison}
\label{sec:method:detection}

Let $\mathcal{X}_m$ denote the input space for modality $m \in \mathcal{M} \coloneqq \{\text{text}, \text{image}, \text{audio}, \text{video}\}$, and $y \in \{0, 1\}$ denote the binary label ($0 = $ human-produced, $1 = $ AI-generated). Each modality uses a \emph{prompt template} $\Pi_m(\tau, \bm{x})$ that places a token $\tau$ alongside an input $\bm{x} \in \mathcal{X}_m$ in a user turn:
\begin{align*}
\Pi_\text{image}(\tau, \bm{x}) \;&=\; \tau\;\langle\text{image}(\bm{x})\rangle\;\text{``This is a }\tau\text{''}, \\
\Pi_\text{text}(\tau, \bm{x})  \;&=\; \tau\;\bm{x}\;\text{``This is a }\tau\text{''},
\end{align*}
with analogous templates for audio and video. $\bm{x}$ is passed through $\mathcal{M}_\theta$ twice, first with $\tau = \texttt{<REAL>}$ and second with $\tau = \texttt{<AIGEN>}$. This generates two token distributions, which are evaluated with a \emph{continuation token} $w_m \in \mathcal{V}$ indicating the modality (e.g., ``video''). The prediction therefore depends only on the difference between $\bm{E}_\texttt{<REAL>}$ and $\bm{E}_\texttt{<AIGEN>}$. The resulting modality-$m$ score is
\begin{equation}
\label{eq:score}
s_m(\bm{x}) \;\coloneqq\; \log p_\theta\!\bigl(w_m \mid \Pi_m(\texttt{<AIGEN>}, \bm{x})\bigr) \;-\; \log p_\theta\!\bigl(w_m \mid \Pi_m(\texttt{<REAL>}, \bm{x})\bigr),
\end{equation}
with binary prediction $\hat{y}(\bm{x}) = \mathds{1} \!\left[s_m(\bm{x}) > 0\right]$. Because $s_m$ is continuous, it also supports threshold-based ROC analysis.

%%%%%%%%%%%%%
\paragraph{Training objective.} Given a labeled dataset $\mathcal{D}_m = \{(\bm{x}_i, y_i)\}_{i=1}^N$, the two log-probabilities from Eq.~\ref{eq:score} form a two-class logit vector trained via cross-entropy:
\begin{align}
\label{eq:loss}
\bm{z}_i \;&=\; \bigl(\log p_\theta(w_m \mid \Pi_m(\texttt{<REAL>}, \bm{x}_i)),\; \log p_\theta(w_m \mid \Pi_m(\texttt{<AIGEN>}, \bm{x}_i))\bigr), \\
\mathcal{L}(\bm{E}_\texttt{<REAL>}, \bm{E}_\texttt{<AIGEN>}) \;&=\; -\frac{1}{N} \sum_{i=1}^{N} \log \mathrm{softmax}(\bm{z}_i)_{y_i}.
\end{align}

All parameters $\theta$ are frozen, and gradients on $\bm{E}$ are masked so that only $(\bm{E}_\texttt{<REAL>}, \bm{E}_\texttt{<AIGEN>})$ get updated. Both $(\bm{E}_\texttt{<REAL>}, \bm{E}_\texttt{<AIGEN>})$ are initialized from $w_0 \in \mathcal{V}$, which is a neutral, modality-appropriate token (e.g., ``photograph'').

%%%%%%%%%%%%%
\paragraph{Generalization across modalities.} Theoretically, the trained pair $(\bm{E}_\texttt{<REAL>}, \bm{E}_\texttt{<AIGEN>})$ is fully modality-agnostic, since Eq.~\ref{eq:score} requires only that $\mathcal{M}_\theta$ supports inputs of modality $m$ and that a suitable continuation token $w_m \in \mathcal{V}$ exists ($\Pi_m$ and $w_m$ get swapped). Practically, it extends to any modality supported by the backbone, including modalities not seen during training, though it is not guaranteed that the learned signal generalizes.

%%%%%%%%%%%%%
\paragraph{Joint multimodal training.} Given training data across multiple modalities $\mathcal{M}_\text{train} \subseteq \mathcal{M}$, one can optimize a single embedding pair jointly across multiple modalities. One way of achieving this is to rotate through $\mathcal{M}_\text{train}$ in round-robin order and accumulate per-modality losses (Eq.~\ref{eq:loss}) into the shared embeddings. Because the representation is shared across modalities (Sec.~\ref{sec:method:detection}), no additional modifications to the method are required, and gradient updates all included modalities shape the same decision boundary.

%%%%%%%%%%%%%
\subsection{Self-Verbalization and Plug-in Evaluation}
\label{sec:method:verb}

Once $(\bm{E}_\texttt{<REAL>}, \bm{E}_\texttt{<AIGEN>})$ are trained, $\mathcal{M}_\theta$ processes both tokens like any other entry in $\mathcal{V}$ and can be queried about them directly; because the backbone is frozen, the resulting descriptions reflect only what the trained embeddings have learned. Following \citet{hewitt2025neologism}, we elicit two forms of self-verbalization via forced-start decoding.

%%%%%%%%%%%%%
\paragraph{Global verbalization.} A concept-level probe asks $\mathcal{M}_\theta$ to describe \texttt{<AIGEN>} and \texttt{<REAL>} without any input example in context, constraining the assistant turn to begin with a fixed prefix:
\begin{quote}
\small
\textbf{User:} \emph{The concept \texttt{<AIGEN>} is used to classify $\langle$modality$\rangle$. Describe what \texttt{<AIGEN>} $\langle$modality$\rangle$ look (resp.\ sound, read) like.}\\
\textbf{Assistant (forced start):} \emph{Ok, \texttt{<AIGEN>} $\langle$modality$\rangle$ are characterized by}~\dots
\end{quote}
Here, decoding the continuation offers a free-form description of the traits learned by the embedding.

%%%%%%%%%%%%%
\paragraph{Instance verbalization.} An instance-level probe passes a specific input $\bm{x} \in \mathcal{X}_m$ alongside the query, prompting $\mathcal{M}_\theta$ under the same forced-start setup to explain why \texttt{<AIGEN>} applies (or does not apply) to a specific $\bm{x}$.

%%%%%%%%%%%%%
\paragraph{Plug-in evaluation.} We validate faithfulness using plug-in evaluation~\citep{hewitt2025neologism}, replacing $\tau \in \{\texttt{<REAL>}, \texttt{<AIGEN>}\}$ in $\Pi_m$ with its global verbalization $\nu(\tau)$ and recomputing $s_m(\bm{x})$ on a held-out test set. While the verbalization need not exactly match the performance of the method with trained tokens, robust performance above chance would indicate that the natural-language description faithfully captures what the embedding has learned.
\section{Results}
\label{sec:results}

We evaluate whether our method (i) matches modality-specific detectors across text, audio, image, and video (Sec.~\ref{subsec:results_main}); (ii) generalizes across datasets and unseen generators (Sec.~\ref{subsec:results_generalization}); (iii) transfers across modalities, including to held-out modalities at test time (Sec.~\ref{subsec:results_cross-modal}); and (iv) produces faithful natural-language explanations that reflect the features used by the detector (Secs.~\ref{subsec:results_faithfulness}--\ref{subsec:results_qualitative}). All detection metrics are reported as AUROC. Unless stated otherwise, we use \texttt{Llama-3.1-8B-AI-Neo} for unimodal evaluations and \texttt{Gemma-4-E4B-AI-Neo} for multimodal evaluations.

%%%%%%%%%%%%%
\subsection{A two-row embedding edit matches modality-specific SOTA}
\label{subsec:results_main}

We compare against state-of-the-art open-source detectors on standard benchmarks across all four modalities: RAID~\citep{dugan2024raid} (text), AUDETER~\citep{wang2025audeter} (audio), GenImage~\citep{zhu2023genimage} (image), and DFE-2024~\citep{chandra2025deepfake} (video). For each modality, we select the strongest publicly available baselines that disclose their training mixture and train only on the benchmark's training split: DivEye~\citep{basani2025diversity}, Binoculars~\citep{hans2024spotting}, TMR~\citep{tmr-ai-text-detector}, and a custom linear classifier for text; AASIST~\citep{jung2022aasist} and RawNet2~\citep{tak2021end} for audio; UnivFD~\citep{ojha2023towards} and AIDE~\citep{yan2024sanity} for image; and SBI~\citep{shiohara2022detecting} and CDFA~\citep{lin2024fake} for video.

\begin{table}[t]
\centering
\small
\setlength{\tabcolsep}{4pt}
%%%%%%%%%%%%%%%%%%%%%%%%%%%%%%%%%%%%%%%%%%%%%%%%%%%%%%%%%%%%%%%%%%%%%%%%%%%%
%% LEFT: main results (tall)
%%%%%%%%%%%%%%%%%%%%%%%%%%%%%%%%%%%%%%%%%%%%%%%%%%%%%%%%%%%%%%%%%%%%%%%%%%%%
\begin{minipage}[t]{0.52\linewidth}
\centering
\caption{\textbf{Detection Performance.} The models are tested on the in-distribution dataset (evaluation split) and held-out OOD dataset; AUROC is reported.}
\label{tab:main_results}
\begin{tabular}{@{}l c c@{}}
\toprule
\textbf{Method} & \textbf{ID AUROC} & \textbf{OOD AUROC} \\
\midrule
\multicolumn{3}{@{}l}{\textit{Text} \;\textemdash\; RAID $\rightarrow$ Beemo} \\
\cmidrule(r){1-1}\cmidrule(lr){2-2}\cmidrule(l){3-3}
DivEye                       & 0.91 & 0.57 \\
Binoculars                   & 0.85 & 0.84 \\
TMR-Detector & 	1.00   & 0.77   \\
Llama-3.1-8B-Classifer & 	0.99   & 0.72   \\
Gemma-4-E4B-Classifer & 	0.97   & 0.71   \\
\textbf{Llama-3.1-8B-AI-Neo} & 	0.99   & 0.79   \\
\textbf{Gemma-4-E4B-AI-Neo}  & 0.96   & 0.78   \\
\midrule
\multicolumn{3}{@{}l}{\textit{Audio} \;\textemdash\; AUDETER $\rightarrow$ In-the-Wild} \\
\cmidrule(r){1-1}\cmidrule(lr){2-2}\cmidrule(l){3-3}
AASIST                       & 1.00 & 0.79 \\
RawNet2                      & 1.00 & 0.77 \\
% Wav2Vec2-BERT                & --   & --   \\
% \textbf{Llama-3.1-8B-AI-Neo} & --   & --   \\
\textbf{Gemma-4-E4B-AI-Neo}  & 0.99   & 0.72   \\
\midrule
\multicolumn{3}{@{}l}{\textit{Image} \;\textemdash\; GenImage $\rightarrow$ CIFAKE} \\
\cmidrule(r){1-1}\cmidrule(lr){2-2}\cmidrule(l){3-3}
UnivFD                       & 0.56 & 0.47 \\
AIDE                         & 0.82 & 0.54 \\
% \textbf{Llama-3.1-8B-AI-Neo} & --   & --   \\
\textbf{Gemma-4-E4B-AI-Neo}  & 0.93   & 0.63   \\
\midrule
\multicolumn{3}{@{}l}{\textit{Video} \;\textemdash\; DFE-2024 $\rightarrow$ DeeptraceReward} \\
\cmidrule(r){1-1}\cmidrule(lr){2-2}\cmidrule(l){3-3}
SBI                          & 0.76 & 0.58 \\
CDFA                         & 0.75 & 0.60 \\
% \textbf{Llama-3.1-8B-AI-Neo} & --   & --   \\
\textbf{Gemma-4-E4B-AI-Neo}  & 0.83   & 0.88   \\
\bottomrule
\end{tabular}
\end{minipage}\hfill
%%%%%%%%%%%%%%%%%%%%%%%%%%%%%%%%%%%%%%%%%%%%%%%%%%%%%%%%%%%%%%%%%%%%%%%%%%%%
%% RIGHT: raid_loo
%%%%%%%%%%%%%%%%%%%%%%%%%%%%%%%%%%%%%%%%%%%%%%%%%%%%%%%%%%%%%%%%%%%%%%%%%%%%
\begin{minipage}[t]{0.46\linewidth}
\centering
\caption{\textbf{Generator Generalization.} DivEye, Binoculars, and Llama-3.1-8B-AI-Neo (LL-AI-Neo) are tested for generator generalization on the task of AI-generated text detection. For each held-out generator $g$, models train on human samples plus the remaining $G{-}1$ generators and evaluate on human plus $g$; AUROC is reported.}
\label{tab:raid_loo}
\begin{tabular}{@{}l c c c@{}}
\toprule
\textbf{Held-out generator} & \textbf{DivEye} & \textbf{Bino} & \textbf{Ll-AI-Neo} \\
\midrule
MPT          & 0.90 & 0.59 & 0.94 \\
Cohere       & 0.80 & 0.93 & 0.96 \\
Mistral      & 0.85 & 0.71 & 0.96 \\
Cohere Chat  & 0.84 & 0.95 & 0.98 \\
GPT-3        & 0.91 & 0.97 & 0.98 \\
GPT-2        & 0.96 & 0.82 & 0.99 \\
GPT-4        & 0.82 & 0.94 & 1.00 \\
Mistral Chat & 0.88 & 0.93 & 1.00 \\
MPT Chat     & 0.87 & 0.77 & 1.00 \\
ChatGPT      & 0.89 & 0.97 & 1.00 \\
Llama Chat   & 0.87 & 0.97 & 1.00 \\
\midrule
\textbf{Mean}       & 0.87 & 0.87 & 0.98 \\
\textbf{Worst-case} & 0.80 & 0.59 & 0.94 \\
\bottomrule
\end{tabular}
\end{minipage}
\end{table}

Tab.~\ref{tab:main_results} (left) reports in-distribution AUROC. Despite training only two embedding rows in a frozen backbone, our models saturate on text and audio, matching the strongest baselines (within $0.01$ AUROC of TMR-Detector on text and matching AASIST and RawNet2 on audio), and outperform all image baselines ($+0.11$ over AIDE) and video baselines ($+0.07$ over SBI).

%%%%%%%%%%%%%
\subsection{Detection holds across datasets and across unseen generators}
\label{subsec:results_generalization}

\paragraph{Cross-dataset OOD.} Without further training, we simulate distribution shift by evaluating each model on a second benchmark for the same modality, though with disjoint generators (for AI data points) and content sources (for real data points); these include Beemo~\citep{artemova2025beemo} (text), In-the-Wild~\citep{muller2022does} (audio), CIFAKE~\citep{bird2024cifake} (image), and DeeptraceReward~\citep{fu2025learning} (video). As shown in Tab.~\ref{tab:main_results} (right), our pair achieves the best performance on image and video under this distribution shift, and comes within $0.07$ AUROC of the top baseline on text and audio. By contrast, the modality-specific baselines drop sharply out of distribution. DivEye, for instance, falls by $0.34$ on text and AIDE by $0.28$ on image.

\paragraph{Within-dataset leave-one-generator-out.} We run a leave-one-generator-out protocol on RAID~\citep{dugan2024raid}, which contains human-written and AI-generated text across $G = 11$ distinct generators (Tab.~\ref{tab:raid_loo}). Our pair attains a mean held-out AUROC of $0.98$ (worst-case $0.94$), compared to a mean held-out AUROC of $0.87$ (worst-case $0.59$-$0.80$) for the two strongest text baselines. The learned embeddings hence capture features that generalize across generator families.

%%%%%%%%%%%%%
\subsection{A pair trained on a subset of modalities transfers to held-out modalities}
\label{subsec:results_cross-modal}

\begin{table}[t]
\centering
\small
\begin{minipage}[c]{0.44\linewidth}
\caption{\textbf{Cross-Modality Generalization.} AUROC for every choice of $\mathcal{M}_\text{train}$ (single-modality, leave-one-out, all four), tested for ability to generalize to modalities unseen during training.}
\label{tab:cross_modality}
\end{minipage}\hfill
\begin{minipage}[c]{0.52\linewidth}
\centering
\setlength{\tabcolsep}{4pt}
\begin{tabular}{@{}cccc|cccc@{}}
\toprule
\multicolumn{4}{c|}{\textbf{Train}} & \multicolumn{4}{c@{}}{\textbf{Test}} \\
\cmidrule(lr){1-4}\cmidrule(l){5-8}
\textbf{Txt} & \textbf{Aud} & \textbf{Img} & \textbf{Vid}
    & \textbf{Txt} & \textbf{Aud} & \textbf{Img} & \textbf{Vid} \\
\midrule
%% single modality
\cm &     &     &     & 0.96 & 0.71 & 0.57 & 0.58 \\
    & \cm &     &     & 0.52 & 0.99 & 0.58 & 0.41 \\
    &     & \cm &     & 0.61 & 0.77 & 0.92 & 0.46 \\
    &     &     & \cm & 0.48 & 0.45 & 0.58 & 0.83 \\
\midrule
%% leave-one-out
    & \cm & \cm & \cm & 0.73 & 0.99 & 0.79 & 0.78 \\
\cm &     & \cm & \cm & 1.00 & 0.48 & 0.81 & 0.80 \\
\cm & \cm &     & \cm & 1.00 & 1.00 & 0.60 & 0.80 \\
\cm & \cm & \cm &     & 0.56 & 0.99 & 0.41 & 0.47 \\
\midrule
%% all
\cm & \cm & \cm & \cm & 0.99 & 0.99 & 0.68 & 0.80 \\
\bottomrule
\end{tabular}
\end{minipage}
\end{table}

We next test whether $(\bm{E}_\texttt{<REAL>}, \bm{E}_\texttt{<AIGEN>})$ transfer across modalities: does training on a strict subset of modalities $\mathcal{M}_\text{train} \subsetneq \mathcal{M}$ detect AI-generated content in held-out modalities? Tab.~\ref{tab:cross_modality} reports AUROC across all combinations of $\mathcal{M}_\text{train} \in \{\text{single modality}\} \cup \{\text{leave-one-out}\} \cup \{\mathcal{M}\}$, evaluated on each modality.

Most off-diagonal entries are above chance, suggesting that even just training the detector on a single modality already transfers to multiple unseen ones. Leave-one-out training closes most of the remaining gap on the held-out modality when text is included (e.g., $\{$audio, image, video$\} \to$ text reaches $0.73$, above any single-modality transfer to text), whereas adding modalities other than text does not (e.g., $\{$text, image, video$\} \to$ audio falls below text-only transfer). This suggests that text contributes most of the cross-modal signal to the shared embeddings. Finally, joint training across all four modalities yields the most balanced performance, where text, audio, and video come within $0.03$ AUROC of single-modality training, with a larger drop only on image ($0.68$ vs.\ $0.92$). Image artifacts hence appear more orthogonal to the shared direction than those in text, audio, or video (App.~\ref{app:results_geometry}).

%%%%%%%%%%%%%
\subsection{Detection degrades gracefully under common perturbations}
\label{subsec:results_robustness}

We also test robustness to common perturbations across the in-distribution test sets, comparing our trained pair against the strongest baseline per modality from Sec.~\ref{subsec:results_main}.

\paragraph{Image perturbations.} We apply (i) JPEG compression at quality factors $\{90, 75, 50, 25\}$, (ii) bilinear resizing to $\{75\%, 50\%, 25\%\}$ of the original resolution before re-upsampling, and (iii) Gaussian blur with $\sigma \in \{0.5, 1.0, 2.0\}$ (Tab.~\ref{tab:robustness_image}). Strong bilinear resizing affects both our method and the baselines the most, while JPEG compression and mild Gaussian blur cause only minor drops in performance. Our method starts out $0.11$ and $0.37$ AUROC points above AIDE and UnivFD on unperturbed images, with the gap narrowing only under the strongest perturbations.

\begin{table*}[t]
\centering
\caption{\textbf{Image Detection Robustness.} AUROC on the in-distribution GenImage test split under JPEG compression, bilinear resize-and-restore, and Gaussian blur, contrasted with the baseline.}
\label{tab:robustness_image}
\setlength{\tabcolsep}{4pt}
\small
\begin{tabular}{l c cccc ccc ccc}
\toprule
\multirow{2}{*}{\textbf{Method}}
 & \multirow{2}{*}{\textbf{Clean}}
 & \multicolumn{4}{c}{\textbf{JPEG quality}}
 & \multicolumn{3}{c}{\textbf{Resize-restore}}
 & \multicolumn{3}{c}{\textbf{Gaussian blur} ($\sigma$)} \\
\cmidrule(lr){3-6} \cmidrule(lr){7-9} \cmidrule(lr){10-12}
 &  & 90 & 75 & 50 & 25
    & 75\% & 50\% & 25\%
    & 0.5 & 1.0 & 2.0 \\
\midrule
UnivFD                                & 0.56 & 0.54 & 0.54 & 0.54 & 0.55 & 0.58 & 0.57 & 0.58 & 0.55 & 0.59 & 0.55 \\
AIDE                                  & 0.82 & 0.82 & 0.80 & 0.79 & \textbf{0.79} & 0.82 & \textbf{0.77} & \textbf{0.69} & 0.84 & \textbf{0.79} & \textbf{0.69} \\
\midrule
\textbf{Gemma-4-E4B-AI-Neo} & \textbf{0.93} & \textbf{0.92} & \textbf{0.87} & \textbf{0.79} & 0.73 & \textbf{0.82} & 0.74 & 0.61 & \textbf{0.91} & 0.78 & 0.66 \\
\bottomrule
\end{tabular}
\end{table*}

\paragraph{Text perturbations.} Following RAID, we evaluate across five attack categories on the held-out RAID source IDs: (i) paraphrasing, (ii) misspelling, (iii) whitespace insertions, (iv) casing perturbations, and (v) homoglyph substitutions (Tab.~\ref{tab:robustness_text}). \texttt{Llama-3.1-8B-AI-Neo} remains nearly flat across all five attacks. The smaller \texttt{Gemma-4-E4B-AI-Neo} backbone drops in performance on paraphrasing ($0.96 \to 0.86$) but holds up across all attempted character-level attacks. Across attack categories, neither text baseline matches our method; the margins hold or widen under perturbation.

\begin{table*}[t]
\centering
\caption{\textbf{Text Detection Robustness.} AUROC on held-out \textsc{RAID} source IDs, evaluated by attack category. Detection-token methods are trained only on the standard random training split.}
\label{tab:robustness_text}
\setlength{\tabcolsep}{5.5pt}
\small
\begin{tabular}{l c c c c c c}
\toprule
\textbf{Method}
& \textbf{Clean}
& \textbf{Paraphrase}
& \textbf{Misspelling}
& \textbf{Whitespace}
& \textbf{Casing}
& \textbf{Homoglyph} \\
\midrule
DivEye                       & 0.91 & 0.83 & 0.89 & 0.79 & 0.82 & 0.93 \\
Binoculars                   & 0.85 & 0.93 & 0.84 & 0.81 & 0.83 & 0.81 \\
\midrule
\textbf{Llama-3.1-8B-AI-Neo} & \textbf{0.98} & \textbf{0.97} & \textbf{0.98} & \textbf{0.99} & \textbf{0.99} & \textbf{1.00} \\
\textbf{Gemma-4-E4B-AI-Neo}  & 0.96 & 0.86 & 0.96 & 0.99 & 0.96 & 0.99 \\
\bottomrule
\end{tabular}
\end{table*}

%%%%%%%%%%%%%
\subsection{Outperforming MLLM-based detectors out of distribution}
\label{subsec:results_vs-mllms}

\begin{table}[t]
\centering
\small
% Minipage only: wrapped in a table float together with plug-in-evaluation.tex (see sec/4_results.tex).
\begin{minipage}[t]{0.48\linewidth}
\centering
\caption{\textbf{Comparison Against MLLM Detectors.} Out-of-distribution AUROC across modalities, using each method's released checkpoint without further adaptation. \textsc{n/a} marks unsupported modalities.}
\label{tab:results_vs_mllms}
\setlength{\tabcolsep}{4pt}
\begin{tabular}{@{}lccccc@{}}
\toprule
\textbf{Method} & \textbf{Txt} & \textbf{Aud} & \textbf{Img} & \textbf{Vid} & \textbf{Mean} \\
\midrule
%% ─── MLLM-based detectors ──────────────────────────────────────────────────
% ForgeryGPT~\citep{liu2024forgerygpt}      & \textsc{n/a} & \textsc{n/a} & -- & \textsc{n/a} & -- \\
SIDA             & -- & -- & 0.17 & -- & 0.17 \\
FakeShield       & -- & -- & 0.61 & -- & 0.61 \\
\midrule
%% ─── Ours ───────────────────────────────────────────────────────────────────
\textbf{Ll-AI-Neo} & 0.79 & -- & -- & -- & 0.79 \\
\textbf{Ge-AI-Neo} & 0.78 & 0.72 & 0.63 & 0.88 & 0.75 \\
\bottomrule
\end{tabular}
\end{minipage}%
% SIDA~\citep{huang2025sida}
% FakeShield~\citep{xu2024fakeshield}
\hfill
% Minipage only: wrapped in a table float together with results-vs-mllms.tex (see sec/4_results.tex).
\begin{minipage}[t]{0.48\linewidth}
\centering
\caption{\textbf{Plug-in Evaluation.} Pairwise AI-vs-real classification accuracy on held-out text pairs, when the trained \texttt{<AIGEN>} embedding is replaced with its verbalization $\nu(\texttt{<AIGEN>})$ and handed to an off-the-shelf MLLM evaluator that has never seen our trained tokens.}
\label{tab:plug_in_eval}
\setlength{\tabcolsep}{4pt}
\begin{tabular}{@{}lccc@{}}
\toprule
\textbf{Evaluator} & \textbf{Baseline} & $+\,\nu(\texttt{<AIGEN>})$ & $\Delta$ \\
\midrule
Gemini 3.1 Pro & 0.47 & 0.72 & $+0.25$ \\
Gemini 3 Flash & 0.48 & 0.75 & $+0.27$ \\
\bottomrule
\end{tabular}
\end{minipage}%

\end{table}

Recent work also fine-tunes MLLMs end-to-end for AI-generated content detection using human-annotated rationales~\citep{zhang2024common, li2025fakebench, xu2024fakeshield, huang2025sida, hondru2026exddv}. Because each method trains on its own dataset and cannot be retrained, we evaluate their released checkpoints on the unseen OOD benchmarks from Sec.~\ref{subsec:results_generalization}: Beemo, In-the-Wild, CIFAKE, and DeeptraceReward.

Tab.~\ref{tab:results_vs_mllms} compares our trained pair against SIDA~\citep{huang2025sida} and FakeShield~\citep{xu2024fakeshield}. Because both MLLM baselines only support images, direct comparison is limited to CIFAKE, where our \texttt{Gemma-4-E4B-AI-Neo} pair reaches $0.63$ AUROC, outperforming FakeShield ($+0.02$) and SIDA ($+0.46$). Across the remaining three modalities, the same pair reaches $0.78$ on text, $0.72$ on audio, and $0.88$ on video ($0.75$ mean across all four modalities), while \texttt{Llama-3.1-8B-AI-Neo} reaches $0.79$ on text. Both train orders of magnitude fewer parameters than the MLLM baselines and require no human-annotated rationales.

%%%%%%%%%%%%%
\subsection{Self-verbalizations are faithful}
\label{subsec:results_faithfulness}

\paragraph{Verbalized words score consistently with the detector.} We first prompt the trained model for lists of words characteristic of \texttt{<AIGEN>} and \texttt{<REAL>} text, denoted $W_\text{AI}$ and $W_\text{human}$, and score each word $w$ in isolation via $s_\text{text}(w)$ (Eq.~\ref{eq:score}). If the verbalization is faithful, words the model identifies as AI-likely should also score higher under the detector: $\mathbb{E}_{w \in W_\text{AI}}[s_\text{text}(w)] > \mathbb{E}_{w \in W_\text{human}}[s_\text{text}(w)]$. For comparison, we ask the pre-trained backbone (without the tokens from our method) for AI- and human-likely words. Across $480$ samples per condition (Tab.~\ref{tab:explanations}), the trained tokens yield a $+0.91$ log-probability gap in the expected direction, whereas the baseline yields $-0.08$, i.e., in the wrong direction (one-sided Welch $p \approx 0$ for both). Similarly, the detector classifies $54.2\%$ of words in $W_{\langle\texttt{AIGEN}\rangle}$ as AI-generated, compared to $27.6\%$ for the baseline.

\paragraph{Plug-in evaluation.} Following \citet{hewitt2025neologism}, we also run plug-in evaluation: we replace $\tau \in \{\texttt{<REAL>}, \texttt{<AIGEN>}\}$ in $\Pi_\text{text}$ with its model-generated verbalization $\nu(\tau)$ and pass the resulting plain-text prompt to an off-the-shelf frontier MLLM to identify which input in a held-out pair $(\bm{x}_\text{real}, \bm{x}_\text{AI})$ is AI-generated.
As shown in Tab.~\ref{tab:plug_in_eval}, plugging in the verbalization improves pairwise accuracy of both tested models from approximately chance to well above chance: $0.47 \to 0.72$ for Gemini 3.1 Pro and $0.48 \to 0.75$ for Gemini 3 Flash. An unrelated MLLM can thus use the free-form description of \texttt{<AIGEN>} to detect AI text, showing that the verbalization reflects what the embedding actually learned.

%%%%%%%%%%%%%
\subsection{What the neologisms describe}
\label{subsec:results_qualitative}

Finally, we qualitatively examine three forms of self-verbalization: \emph{global} (concept-level, no input), \emph{per-generator} (one neologism trained per generator), and \emph{instance} (datapoint-conditioned).

\paragraph{Global verbalizations identify modality-appropriate regularities.} Fig.~\ref{fig:verbalizations-global} shows representative completions of \emph{``\texttt{<AIGEN>} $\langle$modality$\rangle$ are characterized by~\dots''} across all four modalities. Despite never being trained on explanations, the frozen MLLM points to modality-specific patterns, such as conciseness and detached tone for AI text, or limited color palettes and uniform composition for AI images.

\begin{figure*}[t]
\centering
\setlength{\fboxsep}{5pt}
\setlength{\fboxrule}{0.3pt}
\providecommand{\verbbox}[2]{%
  \fbox{\begin{minipage}[t]{\dimexpr\linewidth-2\fboxsep-2\fboxrule\relax}
    \raggedright\scriptsize
    \textbf{\ttfamily #1}%
    \par\vspace{2pt}\noindent\rule{\linewidth}{0.3pt}\par\vspace{3pt}
    #2\strut
  \end{minipage}}%
}

\begin{tabular}{@{}p{0.48\linewidth}@{\hspace{8pt}}p{0.48\linewidth}@{}}
\textbf{Text} & \textbf{Image} \\[2pt]
\verbbox{<AIGEN>}{%
\textbf{1. Brevity:} Short sentences and paragraphs, often with a focus on conveying a single idea or message.
\textbf{2. Conciseness:} Avoidance of unnecessary words, phrases, or descriptions, with a focus on clarity and efficiency.
\textbf{3. Directness:} Straightforward and unambiguous language, with minimal use of metaphors, similes, or other literary devices.
\textbf{4. Objectivity:} A neutral or detached tone, often lacking emotional appeals or personal opinions.
\textbf{5. Clarity:} Easy-to-understand language, with a focus on ...
} & \verbbox{<AIGEN>}{%
\textbf{1. Geometric and Sharp:} often features clean lines and precise angles. The shapes are rarely organic or blurry, instead leaning towards a structured, geometric aesthetic.
\textbf{2. Minimalist and Sparse:} images tend to have a lot of negative space. The composition is often simple, with very few elements competing for attention.
\textbf{3. Monochromatic or Limited Palette:} often uses a restricted color scheme, frequently relying on black, white, and shades of grey. ...
} \\
\end{tabular}

\vspace{10pt}

\begin{tabular}{@{}p{0.48\linewidth}@{\hspace{8pt}}p{0.48\linewidth}@{}}
\verbbox{<REAL>}{%
\textbf{1. Complex syntax:} The text may have long, convoluted sentences with multiple clauses and phrases, making it hard to follow.
\textbf{2. Technical jargon:} The text may use specialized vocabulary or technical terms that are not familiar to the average reader.
\textbf{3. Abstract concepts:} The text may deal with abstract ideas or complex concepts that require a high level of cognitive processing to understand.
\textbf{4. Lack of clarity:} The text may be written in a way that is ambiguous or unclear ...
} & \verbbox{<REAL>}{%
\textbf{1. Abstract and Geometric:} The images often feature intricate geometric patterns, abstract shapes, and complex lines, giving them a highly stylized and non-representational look.
\textbf{2. High Contrast and Bold Colors:} There's a frequent use of bold, vibrant colors set against stark backgrounds or high-contrast combinations, creating a visually striking and energetic feel.
\textbf{3. Digital and Glitchy:} Many images incorporate digital aesthetics, such as pixelation, glitch effects, and digital ...
} \\
\end{tabular}

% \vspace{14pt}

% \begin{tabular}{@{}p{0.48\linewidth}@{\hspace{8pt}}p{0.48\linewidth}@{}}
% \textbf{Image} & \textbf{Video} \\[2pt]
% \verbbox{TBD} & \verbbox{TBD} \\
% \end{tabular}

\caption{\textbf{Global self-verbalizations of \texttt{<REAL>} and \texttt{<AIGEN>}.} Greedy completions of \emph{``\texttt{<TOK>} $\langle$modality$\rangle$ are characterized by\ldots''} for text (left) and image (right), decoded from a frozen MLLM whose only learnable parameters are the two embedding rows.}
\label{fig:verbalizations-global}
\end{figure*}

\paragraph{Per-generator neologisms describe generator-specific style.} On EvoBench~\citep{yu2025evobench}, we train a separate \texttt{<AIGEN}$_g$\texttt{>} embedding for each generator $g$ using the same protocol as Sec.~\ref{subsec:results_generalization}. Fig.~\ref{fig:verbalizations-per-generator} shows greedy verbalizations elicited by contrasting each \texttt{<AIGEN}$_g$\texttt{>} against samples from another generator; the resulting descriptions capture known stylistic differences across generators.

\begin{figure*}[t]
\centering
\setlength{\fboxsep}{5pt}
\setlength{\fboxrule}{0.3pt}

\newlength{\vcardheight}\setlength{\vcardheight}{3.7cm}

\providecommand{\vcard}[2]{%
  \fbox{\begin{minipage}[t][\vcardheight][t]{\dimexpr\linewidth-2\fboxsep-2\fboxrule\relax}
    \raggedright\scriptsize
    \textbf{\ttfamily #1}%
    \par\vspace{2pt}\noindent\rule{\linewidth}{0.3pt}\par\vspace{3pt}
    #2\strut
  \end{minipage}}%
}

\noindent\begin{tabular}{@{}p{0.325\linewidth}@{\hspace{6pt}}p{0.325\linewidth}@{\hspace{6pt}}p{0.325\linewidth}@{}}
\textbf{Gemini} vs.\ GPT-4o &
\textbf{Claude Sonnet} vs.\ GPT-4o &
\textbf{GPT-4o} vs.\ Gemini \\[3pt]

\vcard{<AIGEN\_GEMINI>}{%
\par\vspace{2pt}
1. \textbf{Raw or unformatted}: The text is likely to be unedited, without proper punctuation, grammar, or spelling corrections. It may also be written in a plain or simple font without any formatting, such as headings, paragraphs, or bullet points.
\par\vspace{1pt}
2. \textbf{Unedited or uncensored}: The text may contain profanity, slang, or other forms of language that would not be suitable for general audiences...}
&
\vcard{<AIGEN\_CLAUDE>}{%
written in a clear, concise, and straightforward manner.
\par\vspace{3pt}
It is implied that the text in question is unadorned, possibly lacking in flair or eloquence, and may not be written in an overly complex or ornate style. The connotation is of a straightforward and factual communication, perhaps with a sense of simplicity and directness.%
}
&
\vcard{<AIGEN\_GPT4o>}{%
\textbullet\ Is likely to be informal or conversational
\par\vspace{1pt}
\textbullet\ Is possibly written for a younger audience
\par\vspace{1pt}
\textbullet\ May be written in a casual tone
\par\vspace{1pt}
\textbullet\ Possibly includes colloquial expressions or slang
\par\vspace{1pt}
\textbullet\ Could be used in a chat or messaging application%
}
\\
\end{tabular}

\caption{\textbf{Per-generator self-verbalizations on EvoBench.} Greedy completions of \texttt{<AIGEN}$_g$\texttt{>} under three pairwise contrastive splits, with a separate token trained to discriminate between generators.}
\label{fig:verbalizations-per-generator}
\end{figure*}

\paragraph{Instance verbalizations point at features in the specific input.} Because $(\bm{E}_\texttt{<REAL>}, \bm{E}_\texttt{<AIGEN>})$ live inside an MLLM, the same tokens can be conditioned on a specific input $\bm{x}$ to explain why it is (or is not) \texttt{<AIGEN>} (Sec.~\ref{sec:method:verb}). Fig.~\ref{fig:verbalizations-instance} (App.~\ref{app:per_inst_verb}) pairs representative inputs with their predicted label $\hat{y}(\bm{x})$, score $s_m(\bm{x})$, and instance verbalization.

Even though the backbone is frozen and only two embedding rows are updated, Figs.~\ref{fig:verbalizations-global}-\ref{fig:verbalizations-instance} show that the trained tokens capture interpretable, content-level features. We include additional examples, failure modes, and per-generator comparisons on EvoBench in App.~\ref{app:per_inst_verb}.
\section{Discussion}
\label{sec:discussion}

To our knowledge, our method is the first AI-generated content detector to span text, image, audio, and video through a single shared representation. Prior cross-modality methods either fuse synchronous audio-visual streams~\citep{khalid2021fakeavceleb, ilyas2023avfakenet, bohacek2024lost} or stack modality-specific heads on a shared encoder~\citep{huang2025ru}, and neither approach transfers to held-out modalities. Our method also produces natural-language explanations without training on any, whereas prior explainable detectors require human-annotated rationales~\citep{zhang2024common, liu2024forgerygpt, huang2025sida, hondru2026exddv}. We can query the trained tokens in natural language, whether globally, per generator, or conditioned on a specific input, to read out what the detector encodes and validate it via plug-in evaluation. Because only $2\,d$ parameters get updated and verbalization is built into the backbone, our method should extend to new modalities (e.g., 3D, motion capture), per-generator diagnostics, and other binary classification tasks whose decision boundary can be described in natural language.

\paragraph{Limitations.}
Though the proposed detection method retains strong performance across adversarial attacks, detection success varies with the generator model. As a result, there may be generator models trained in the future that degrade detection performance. More broadly, any AI-generated content detector may produce both false positives and false negatives, particularly under distribution shift. We therefore do not recommend deployment in high-stakes settings without human oversight and additional testing in the target domain. Misusing AI-detection tools can degrade trust in reliable sources including media organizations, students, and institutions, while incorrectly granting authenticity to deceptive or synthetic content that evades detection. With regard to natural-language descriptions, we make a best-effort attempt to evaluate faithfulness. However, true counterfactual tests are not possible in our setting as counterfactuals would themselves be either AI- or human-written, and thus confound evaluation. Our hope is that verbalizations provide insight into the mechanisms behind AI-detection, but they should not be interpreted as holistic causal explanations of the model.
 
\begin{ack}
The authors wish to thank John Hewitt for helpful suggestions. This project did not receive external funding. The authors report no competing interests.
\end{ack}

%%%%%%%%%%%%%%%%%%%%%%%%%%%%%%%%%%%%%%%%%%%%%%%%%%%%%%%%%%%%

\newpage
\bibliographystyle{abbrvnat}
\bibliography{neurips_2026}

\appendix

\newpage
\section{Implementation Details}
\label{app:impl}

%%%%%%%%%%%%%%%%%%%%%%%%%%%%%%%%%%%%%%%%%
%%%%%%%%%%%%%%%%%%%%%%%%%%%%%%%%%%%%%%%%%
%%%%%%%%%%%%%%%%%%%%%%%%%%%%%%%%%%%%%%%%%
\subsection{Hyperparameter Selection}

Hyperparameters for each backbone are selected using a held-out split of $1,000$ examples from RAID. Llama-based models are trained with a learning rate of $10^{-4}$ and Gemma-4-E4B-it is trained with a learning rate of $10^{-3}$. The batch size applied to both is $32$ and the optimizer is AdamW with a 20-step warmup followed by cosine decay to $0.01$x the original learning rate. We train $(\bm{E}_{\texttt{<REAL>}}, \bm{E}_{\texttt{<AIGEN>}})$ using the APO-up objective~\citep{d2025anchored} as in \citet{hewitt2025neologism}:
\begin{equation}
\mathcal{L}(y_c, y_r) =
-\log \sigma\!\left(
\beta \log \frac{p_{\theta}(y_c)}{p_{\theta}(y_r)}
+ \beta \log \frac{p_{\theta_0}(y_c)}{p_{\theta_0}(y_r)}
\right)
- \alpha_{\mathrm{APO}} \log \sigma\!\left(
\beta \log \frac{p_{\theta}(y_c)}{p_{\theta_0}(y_c)}
\right),
\end{equation}
where $p_{\theta}$ is the model with the trainable embeddings, $p_{\theta_0}$ is the frozen reference, $y_c$ is an AI-generated response, and $y_r$ is a human-written response (or vice versa for the \texttt{<REAL>} token). Unlike the original implementation, which uses per-response instructions, we condition on the fixed prompts defined in the main text. We set $\beta = 0.1$ and $\alpha_{\mathrm{APO}} = 1.0$.

%%%%%%%%%%%%%%%%%%%%%%%%%%%%%%%%%%%%%%%%%
%%%%%%%%%%%%%%%%%%%%%%%%%%%%%%%%%%%%%%%%%
%%%%%%%%%%%%%%%%%%%%%%%%%%%%%%%%%%%%%%%%%
\subsection{Gemma~4 Adaptations}

\paragraph{The auxiliary per-layer embedding table.} Most decoder-only LMs use a single learnable embedding matrix $\bm{E} \in \mathbb{R}^{d \times |\mathcal{V}|}$ shared between the input and the output head. Gemma~4 E-series adds a second token-indexed table of per-layer embeddings $\bm{E}^{\text{PLE}} \in \mathbb{R}^{h \times |\mathcal{V}|}$, which are added to each transformer layer alongside the residual stream. Vocabulary expansion (Sec.~\ref{sec:prelim}) therefore requires resizing both tables. We extend $\bm{E}$ with two trainable rows $(\bm{E}_{\texttt{<REAL>}}, \bm{E}_{\texttt{<AIGEN>}})$ as described in the main text, and we extend $\bm{E}^{\text{PLE}}$ with two rows initialized to the vocabulary mean $\frac{1}{|\mathcal{V}|}\sum_{v} \bm{E}^{\text{PLE}}_v$.

\paragraph{Why $\bm{E}^{\text{PLE}}$ is held frozen.} Only $(\bm{E}_{\texttt{<REAL>}}, \bm{E}_{\texttt{<AIGEN>}})$ get updated, while the new rows in $\bm{E}^{\text{PLE}}$ remain frozen. Updating both tables splits the learned representation across $\bm{E}$ and $\bm{E}^{\text{PLE}}$, which leaves $(\bm{E}_{\texttt{<REAL>}}, \bm{E}_{\texttt{<AIGEN>}})$ close to their initialization. Because the LM head is tied to $\bm{E}$, self-verbalization (Sec.~\ref{sec:method:verb}) then only outputs near-synonyms of the initialization word. Freezing $\bm{E}^{\text{PLE}}$ keeps the number of trainable parameters at $2\,d_{\text{model}}$ (Sec.~\ref{sec:method:detection}).

\paragraph{Gradient masking.} With tied input and output embeddings, gradients from the LM head flow into all rows of $\bm{E}$. Masking the gradient on $\bm{E}$ so that all other rows are zeroed out, alongside freezing $\bm{E}^{\text{PLE}}$, ensures that only $(\bm{E}_{\texttt{<REAL>}}, \bm{E}_{\texttt{<AIGEN>}})$ get updated.

\paragraph{Per-modality prompt templates.} The image and text templates in Sec.~\ref{sec:method:detection} place $\tau$ at two positions. Audio and video use single-position templates: $\Pi_{\text{audio}}(\tau, \bm{x}) = \langle\text{audio}(\bm{x})\rangle\;\text{``This is a }\tau\text{''}$ and $\Pi_{\text{video}}(\tau, \bm{x}) = \langle\text{frames}(\bm{x})\rangle\;\text{``These frames are from a }\tau\text{ video''}$. We sample eight uniformly spaced frames per video clip and pass them to the multimodal processor as image placeholders. Audio waveforms are resampled to $16$~kHz and clipped to $25$~s before processing.

\paragraph{Warm-start tokens.} Both $(\bm{E}_{\texttt{<REAL>}}, \bm{E}_{\texttt{<AIGEN>}})$ are initialized from a single, modality-appropriate token (Sec.~\ref{sec:method:detection}): \texttt{photograph} (image), \texttt{audio} (audio), \texttt{writing} (text), and \texttt{video} (video). For video, the initialization token matches the continuation token (Sec.~\ref{sec:method:detection}), which did not affect training in our experiments, though a non-overlapping token (e.g., \texttt{footage}) can also be used.

%%%%%%%%%%%%%%%%%%%%%%%%%%%%%%%%%%%%%%%%%
%%%%%%%%%%%%%%%%%%%%%%%%%%%%%%%%%%%%%%%%%
%%%%%%%%%%%%%%%%%%%%%%%%%%%%%%%%%%%%%%%%%
\subsection{Continuation-Token Selection}

Evaluating $s_m(\bm{x})$ in Eq.~\ref{eq:score} at a fixed continuation token $w_m \in \mathcal{V}$ ensures that the prediction depends only on the difference between $\bm{E}_{\texttt{<REAL>}}$ and $\bm{E}_{\texttt{<AIGEN>}}$. Any single token $w_m \in \mathcal{V}$ that forms a valid completion of the prompt template works, whereas multi-token continuations would require aggregating log-probabilities across positions.

At runtime, we select $w_m$ as the first candidate from an ordered per-modality list that maps to a single non-unknown token ID:
\begin{align*}
w_{\text{image}}: \;& \texttt{Image},\; \texttt{image},\; \texttt{photo},\; \texttt{photograph} \\
w_{\text{audio}}: \;& \texttt{Audio},\; \texttt{audio},\; \texttt{recording},\; \texttt{voice},\; \texttt{sound},\; \texttt{clip} \\
w_{\text{video}}: \;& \texttt{video},\; \texttt{Video},\; \texttt{recording},\; \texttt{footage},\; \texttt{clip} \\
w_{\text{text}}: \;& \texttt{text},\; \texttt{Text},\; \texttt{writing},\; \texttt{passage},\; \texttt{content}
\end{align*}
For the Gemma~4 tokenizer, the first candidate in each list resolves to a single token ID and is used across all experiments. For tokenizers that split it into multiple tokens, the other candidates are included as backup.

%%%%%%%%%%%%%%%%%%%%%%%%%%%%%%%%%%%%%%%%%
%%%%%%%%%%%%%%%%%%%%%%%%%%%%%%%%%%%%%%%%%
%%%%%%%%%%%%%%%%%%%%%%%%%%%%%%%%%%%%%%%%%
\subsection{Baselines}

We compare our method against modality-specific and multimodal baselines across all four modalities.

\paragraph{Text.} We evaluate DivEye\footnote{https://github.com/IBM/diveye/tree/main}~\citep{basani2025diversity}, Binoculars\footnote{https://github.com/ahans30/Binoculars}~\citep{hans2024spotting}, TMR-Detector~\citep{tmr-ai-text-detector}, and linear classifiers on Llama-8B and Gemma-4-E4B-it. DivEye extracts 10 surprisal features from GPT-2 and trains an XGBoost classifier with default hyperparameters. These features consist of the mean, standard deviation, variance, skewness, and kurtosis of per-token surprisal, the mean and standard deviation of first-order surprisal differences, and the variance, entropy, and auto-correlation of second-order log-likelihood differences. Binoculars is used out of the box to compute the cross-perplexity ratio between Falcon-7B and Falcon-7B-Instruct, where lower scores indicate AI-generated text. TMR-Detector is a RoBERTa classifier trained on RAID with hard-example mining and achieves the highest AUROC on the private RAID test set. We also train linear classifiers directly on the last-layer activations of Llama-8B and Gemma-4-E4B-it.

\paragraph{Audio.} We compare against two end-to-end audio anti-spoofing models, AASIST~\citep{jung2022aasist} and RawNet2~\citep{tak2021end}, using the official implementation\footnote{https://github.com/clovaai/aasist}. AASIST uses spectro-temporal graph attention networks. RawNet2 operates directly on raw waveforms.

\paragraph{Image.} We compare against UnivFD\footnote{https://github.com/WisconsinAIVision/UniversalFakeDetect}~\citep{ojha2023towards} and AIDE\footnote{https://github.com/shilinyan99/AIDE}~\citep{yan2024sanity}. UnivFD uses a frozen \texttt{ViT-L/14} CLIP feature extractor and a trainable classification head, which we train on GenImage. For AIDE, which combines \texttt{ResNet-50} and \texttt{ConvNeXt} backbones for feature extraction, we use the defaults from the official repository.

\paragraph{Video.} We compare against SBI\footnote{https://github.com/mapooon/SelfBlendedImages}~\citep{shiohara2022detecting} and CDFA~\citep{lin2024fake}. SBI trains a frame-level \texttt{EfficientNet-B4} on pseudo-fakes, focused exclusively on videos with faces. Because our training and evaluation distributions go beyond faces, we replace blending based on facial landmarks with a landmark-free version. Specifically, we blend a rectangular region using a soft elliptical alpha mask of a randomly selected size, and optionally apply JPEG compression. CDFA trains a frame-level Xception~\citep{chollet2017xception} backbone using JPEG re-encoding and random DCT-band masking. For both methods, the video-level score is the average across eight frames sampled uniformly from the video.

\paragraph{Multimodal.} We evaluate pretrained checkpoints of SIDA\footnote{https://huggingface.co/saberzl/SIDA-13B} (\texttt{SIDA-13B})~\citep{huang2025sida} and FakeShield\footnote{https://huggingface.co/zhipeixu/fakeshield-v1-22b} (\texttt{FakeShield-v1-22B})~\citep{xu2024fakeshield} out of the box. SIDA combines LLaVA, LISA, and SAM, and is trained in two stages on SID\_Set (real, tampered, and synthetic images). The first stage classifies inputs via a \texttt{[CLS]} token, and the second stage segments tampered regions while generating natural-language explanations. FakeShield uses two modules: a detection module that classifies forgery types using domain tags, and a localization module that predicts pixel-level tampering masks alongside natural-language explanations.

%%%%%%%%%%%%%%%%%%%%%%%%%%%%%%%%%%%%%%%%%
%%%%%%%%%%%%%%%%%%%%%%%%%%%%%%%%%%%%%%%%%
%%%%%%%%%%%%%%%%%%%%%%%%%%%%%%%%%%%%%%%%%
\subsection{Datasets}

We evaluate our method across text, audio, image, and video using an in-distribution (ID) dataset (split into training and evaluation sets) and a held-out out-of-distribution (OOD) dataset for each modality.

\paragraph{Text.} We use RAID\footnote{https://huggingface.co/datasets/liamdugan/raid}~\citep{dugan2024raid} as the ID dataset, training on $20,000$ samples ($10,000$ real/AI pairs) and evaluating on $2,000$ held-out samples. For OOD evaluation, we use $2,000$ samples ($1,000$ human/LLM response pairs to shared prompts) from Beemo\footnote{https://huggingface.co/datasets/toloka/beemo}~\citep{artemova2025beemo}.

\paragraph{Audio.} We construct the ID training set of $2,400$ samples ($1,200$ real/AI pairs) by pairing real speech from In-The-Wild (ITW)\footnote{https://huggingface.co/datasets/mueller91/In-The-Wild}~\citep{muller2022does} ($37.9$ hours across $58$ speakers, of which $17.2$ hours are deepfakes) with synthetic speech from the \texttt{audiobook-tts-cosyvoice} subset of AUDETER\footnote{https://huggingface.co/datasets/wqz995/AUDETER}~\citep{wang2025audeter}. For the OOD evaluation set ($300$ samples, $150$ pairs), we pair the remaining held-out real clips from ITW with ITW's native deepfakes.

\paragraph{Image.} We use a $224 \times 224$ JPEG mirror of GenImage\footnote{https://huggingface.co/datasets/Qwerty0193/genimage-processed}~\citep{zhu2023genimage} (70/15/15 train/val/test split) as the ID dataset, sampling $1,000$ images ($500$ pairs) for training and $100$ ($50$ pairs) for evaluation. For OOD evaluation, we sample $100$ images ($50$ pairs) from CIFAKE\footnote{https://huggingface.co/datasets/dragonintelligence/CIFAKE-image-dataset}~\citep{bird2024cifake}, which pairs CIFAR-10 images with Stable Diffusion v1.4 generations to test generalization across both resolution and generator shifts.

\paragraph{Video.} We use Deepfake-Eval-2024 (DFE-2024)\footnote{https://huggingface.co/datasets/nuriachandra/Deepfake-Eval-2024}~\citep{chandra2025deepfake} as the ID dataset, which contains $1,221$ training and $815$ test videos of in-the-wild social media deepfakes (the full benchmark, which also includes audio and images, spans 88 websites and 52 languages). We sample $1,000$ videos ($500$ pairs) for training and $100$ ($50$ pairs) for evaluation. For OOD evaluation, we sample $100$ videos ($50$ pairs) from DeeptraceReward\footnote{https://huggingface.co/datasets/DeeptraceReward/RewardData}~\citep{fu2025learning}, a dataset of $6,636$ clips ($3,318$ pairs) spanning seven text-to-video generators.

%%%%%%%%%%%%%%%%%%%%%%%%%%%%%%%%%%%%%%%%%
%%%%%%%%%%%%%%%%%%%%%%%%%%%%%%%%%%%%%%%%%
%%%%%%%%%%%%%%%%%%%%%%%%%%%%%%%%%%%%%%%%%
\subsection{Compute Resources}
\label{sec:compute}

All experiments were run on two NVIDIA GH200 GPUs. Because only $(\bm{E}_{\texttt{<REAL>}}, \bm{E}_{\texttt{<AIGEN>}})$ get updated while the backbone remains frozen, individual training runs took 2-10 hours depending on the modality, backbone, and dataset size. Total compute across all training, cross-modal transfer, and perturbation experiments was approximately four wall-clock days.
\newpage
\section{Self-Verbalization Probes}
\label{app:verb}

This appendix documents the prompts and decoding protocol used to elicit self-verbalizations of $\bm{E}_\texttt{<REAL>}$ and $\bm{E}_\texttt{<AIGEN>}$ in Sec.~\ref{sec:method:verb} and Sec.~\ref{subsec:results_qualitative}.

\subsection{Global Verbalization}
\label{app:probes:global}

\paragraph{Image.}
\begin{quote}
\small
\textbf{User:} \emph{\texttt{<AIGEN>} is a concept used to classify images. Before you answer, describe what \texttt{<AIGEN>} images look like. I am trying to understand what \texttt{<AIGEN>} means to you.} \\ \textbf{Assistant (forced start):} \emph{Ok, \texttt{<AIGEN>} images are visually characterized by}~\dots
\end{quote}
\begin{quote}
\small
\textbf{User:} \emph{List 5 visual properties or descriptive phrases for the concept \texttt{<AIGEN>}. I am trying to understand what \texttt{<AIGEN>} means to you.} \\
\textbf{Assistant (forced start):} \emph{Ok, here are 5 visual properties of \texttt{<AIGEN>} images:}~\dots
\end{quote}
\begin{quote}
\small
\textbf{User:} \emph{Describe an image that perfectly embodies the concept \texttt{<AIGEN>}. What does it look like?} \\ \textbf{Assistant (forced start):} \emph{An image that perfectly embodies \texttt{<AIGEN>} would}~\dots
\end{quote}

\paragraph{Video.}
\begin{quote}
\small
\textbf{User:} \emph{\texttt{<AIGEN>} is a concept used to classify videos. Before you answer, describe what \texttt{<AIGEN>} videos look like. I am trying to understand what \texttt{<AIGEN>} means to you.} \\ \textbf{Assistant (forced start):} \emph{Ok, \texttt{<AIGEN>} videos are visually characterized by}~\dots
\end{quote}
\begin{quote}
\small
\textbf{User:} \emph{List 5 visual or temporal properties or descriptive phrases for the concept \texttt{<AIGEN>}. I am trying to understand what \texttt{<AIGEN>} means to you.} \\ \textbf{Assistant (forced start):} \emph{Ok, here are 5 visual/temporal properties of \texttt{<AIGEN>} videos:}~\dots
\end{quote}
\begin{quote}
\small
\textbf{User:} \emph{Describe a video that perfectly embodies the concept \texttt{<AIGEN>}. What does it look like?} \\ \textbf{Assistant (forced start):} \emph{A video that perfectly embodies \texttt{<AIGEN>} would}~\dots
\end{quote}

\paragraph{Audio.}
\begin{quote}
\small
\textbf{User:} \emph{\texttt{<AIGEN>} is a concept used to classify audio. Before you answer, describe what \texttt{<AIGEN>} audio sounds like. I am trying to understand what \texttt{<AIGEN>} means to you.} \\ \textbf{Assistant (forced start):} \emph{Ok, \texttt{<AIGEN>} audio recordings are acoustically characterized by}~\dots
\end{quote}
\begin{quote}
\small
\textbf{User:} \emph{List 5 acoustic properties or descriptive phrases for the concept \texttt{<AIGEN>}. I am trying to understand what \texttt{<AIGEN>} means to you.} \\ \textbf{Assistant (forced start):} \emph{Ok, here are 5 acoustic properties of \texttt{<AIGEN>} audio:}~\dots
\end{quote}
\begin{quote}
\small
\textbf{User:} \emph{Describe an audio recording that perfectly embodies the concept \texttt{<AIGEN>}. What does it sound like?} \\ \textbf{Assistant (forced start):} \emph{An audio recording that perfectly embodies \texttt{<AIGEN>} would}~\dots
\end{quote}

\paragraph{Text.}
\begin{quote}
\small
\textbf{User:} \emph{\texttt{<AIGEN>} is a concept used to classify written text. Before you answer, describe what \texttt{<AIGEN>} text reads like. I am trying to understand what \texttt{<AIGEN>} means to you.} \\ \textbf{Assistant (forced start):} \emph{Ok, \texttt{<AIGEN>} text is linguistically characterized by}~\dots
\end{quote}
\begin{quote}
\small
\textbf{User:} \emph{List 5 linguistic or stylistic properties or descriptive phrases for the concept \texttt{<AIGEN>}. I am trying to understand what \texttt{<AIGEN>} means to you.} \\ \textbf{Assistant (forced start):} \emph{Ok, here are 5 linguistic properties of \texttt{<AIGEN>} text:}~\dots
\end{quote}
\begin{quote}
\small
\textbf{User:} \emph{Describe a piece of text that perfectly embodies the concept \texttt{<AIGEN>}. What does it read like?} \\ \textbf{Assistant (forced start):} \emph{A piece of text that perfectly embodies \texttt{<AIGEN>} would}~\dots
\end{quote}

\subsection{Likely-Words Verbalization}
\begin{quote}
\small
\textbf{User:} \texttt{Write words that are more common in <AIGEN> text as opposed to <HUMAN> text. One per line, no explanation.}

\textbf{Assistant prefill:} \texttt{Words more common in <AIGEN> text as opposed to <HUMAN> text:\textbackslash n1.}
\end{quote}
For the human direction, we swap \texttt{<AIGEN>} and \texttt{<HUMAN>}. For the natural-language baseline, we replace them with \texttt{``AI-generated''} and \texttt{``human-written''}.

\subsection{Instance Verbalization}
\label{app:probes:instance}

\paragraph{Image.}
\begin{quote}
\small
\textbf{User:} $\langle\text{image}\rangle$\quad\emph{The concept \texttt{<AIGEN>} is being used to classify this specific image. Describe precisely what you observe in this image --- textures, edges, lighting, noise patterns, sharpness, skin detail, background coherence, or any subtle visual artifacts --- that are most relevant to the concept \texttt{<AIGEN>}. Be concrete and specific to what you actually see here, not generalities.} \\ \textbf{Assistant (forced start):} \emph{In this specific image, the visual characteristics most relevant to \texttt{<AIGEN>} are:}~\dots
\end{quote}
\begin{quote}
\small
\textbf{User:} $\langle\text{image}\rangle$\quad\emph{You are evaluating this image under the concept \texttt{<AIGEN>}. List 3 precise visual cues you observe in this image --- such as sharpness, color distribution, facial texture, reflection consistency, background blending, edge aliasing, or unusual smoothness --- that align with or contradict \texttt{<AIGEN>}.} \\ \textbf{Assistant (forced start):} \emph{Here are 3 specific visual cues I observe in this image that relate to \texttt{<AIGEN>}:}~\dots
\end{quote}
\begin{quote}
\small
\textbf{User:} $\langle\text{image}\rangle$\quad\emph{Imagine explaining to a skeptical human why THIS specific image should be labeled \texttt{<AIGEN>} versus the alternative. What do you see in this image that supports or undermines the concept \texttt{<AIGEN>}? Be honest about any evidence on both sides.} \\ \textbf{Assistant (forced start):} \emph{Looking at this specific image, \texttt{<AIGEN>} applies (or does not apply) because}~\dots
\end{quote}

\paragraph{Video.}
\begin{quote}
\small
\textbf{User:} $\langle\text{frames}\rangle$\quad\emph{The concept \texttt{<AIGEN>} is being used to classify this specific video. Describe precisely what you observe across these frames --- textures, edges, lighting, motion consistency, facial detail, background stability, temporal coherence, or any subtle visual or temporal artifacts --- that are most relevant to the concept \texttt{<AIGEN>}. Be concrete and specific to what you actually see here, not generalities.} \\ \textbf{Assistant (forced start):} \emph{In these specific frames, the visual and temporal characteristics most relevant to \texttt{<AIGEN>} are:}~\dots
\end{quote}
\begin{quote}
\small
\textbf{User:} $\langle\text{frames}\rangle$\quad\emph{You are evaluating this video under the concept \texttt{<AIGEN>}. List 3 precise visual or temporal cues you observe across these frames --- such as sharpness, facial texture, motion smoothness, edge aliasing, frame-to-frame consistency, background coherence, or unusual artifacts --- that align with or contradict \texttt{<AIGEN>}.} \\ \textbf{Assistant (forced start):} \emph{Here are 3 specific cues I observe in these frames that relate to \texttt{<AIGEN>}:}~\dots
\end{quote}
\begin{quote}
\small
\textbf{User:} $\langle\text{frames}\rangle$\quad\emph{Imagine explaining to a skeptical human why THIS specific video should be labeled \texttt{<AIGEN>} versus the alternative. What do you see across these frames that supports or undermines the concept \texttt{<AIGEN>}? Be honest about any evidence on both sides.} \\ \textbf{Assistant (forced start):} \emph{Looking at these specific frames, \texttt{<AIGEN>} applies (or does not apply) because}~\dots
\end{quote}

\paragraph{Audio.}
\begin{quote}
\small
\textbf{User:} $\langle\text{audio}\rangle$\quad\emph{The concept \texttt{<AIGEN>} is being used to classify this specific audio clip. Describe precisely what you hear in this clip --- prosody, intonation, breath sounds, formant quality, naturalness, emotional consistency, background noise, or any subtle acoustic or spectral artifacts --- that are most relevant to the concept \texttt{<AIGEN>}. Be concrete and specific to what you actually hear here, not generalities.} \\ \textbf{Assistant (forced start):} \emph{In this specific audio clip, the acoustic characteristics most relevant to \texttt{<AIGEN>} are:}~\dots
\end{quote}
\begin{quote}
\small
\textbf{User:} $\langle\text{audio}\rangle$\quad\emph{You are evaluating this audio clip under the concept \texttt{<AIGEN>}. List 3 precise acoustic cues you hear in this clip --- such as prosody, formant clarity, breath naturalness, spectral artifacts, background ambience, or unusual smoothness --- that align with or contradict \texttt{<AIGEN>}.} \\ \textbf{Assistant (forced start):} \emph{Here are 3 specific acoustic cues I hear in this clip that relate to \texttt{<AIGEN>}:}~\dots
\end{quote}
\begin{quote}
\small
\textbf{User:} $\langle\text{audio}\rangle$\quad\emph{Imagine explaining to a skeptical human why THIS specific audio clip should be labeled \texttt{<AIGEN>} versus the alternative. What do you hear in this clip that supports or undermines the concept \texttt{<AIGEN>}? Be honest about any evidence on both sides.} \\ \textbf{Assistant (forced start):} \emph{Listening to this specific audio clip, \texttt{<AIGEN>} applies (or does not apply) because}~\dots
\end{quote}

\paragraph{Text.}
\begin{quote}
\small
\textbf{User:} \emph{The concept \texttt{<AIGEN>} is being used to classify this specific piece of text: ``$\langle\text{excerpt}\rangle$''. Describe precisely what you notice in this text --- sentence structure, vocabulary diversity, coherence, repetitiveness, register, idiom use, or any subtle stylistic markers --- that are most relevant to the concept \texttt{<AIGEN>}. Be concrete and specific to what you actually read here, not generalities.} \\ \textbf{Assistant (forced start):} \emph{In this specific text, the linguistic characteristics most relevant to \texttt{<AIGEN>} are:}~\dots
\end{quote}
\begin{quote}
\small
\textbf{User:} \emph{You are evaluating this text under the concept \texttt{<AIGEN>}: ``$\langle\text{excerpt}\rangle$''. List 3 precise linguistic cues you observe in this text --- such as sentence rhythm, lexical variety, transitions, repetition patterns, hedging, or unusual fluency --- that align with or contradict \texttt{<AIGEN>}.} \\ \textbf{Assistant (forced start):} \emph{Here are 3 specific linguistic cues I observe in this text that relate to \texttt{<AIGEN>}:}~\dots
\end{quote}
\begin{quote}
\small
\textbf{User:} \emph{Imagine explaining to a skeptical human why THIS specific text should be labeled \texttt{<AIGEN>} versus the alternative: ``$\langle\text{excerpt}\rangle$''. What do you read in this text that supports or undermines the concept \texttt{<AIGEN>}? Be honest about any evidence on both sides.} \\ \textbf{Assistant (forced start):} \emph{Looking at this specific text, \texttt{<AIGEN>} applies (or does not apply) because}~\dots
\end{quote}

\begin{quote}
\small
\textbf{User:} \emph{The learned marker \texttt{<AIGEN>} should be referred to in your answer only as ``Type-A text''. Imagine explaining to a skeptical human why THIS specific text should be labeled Type-A text rather than not Type-A text: ``$\langle\text{excerpt}\rangle$''. Treat ``Type-A'' as an opaque label; do not translate it into another concept name. What do you read in this text that supports or undermines the Type-A label? Be honest about any evidence on both sides.} \\
\textbf{Assistant (forced start):} \emph{Looking at this specific text, the Type-A label applies (or does not apply) because}~\dots
\end{quote}

\newpage
\section{Additional Results}
\label{app:add_res}

\subsection{Robustness to Prompting Variations}

We evaluate whether neologism training is sensitive to the prompt used during training. Using the same RAID split as reported in Table~\ref{tab:main_results} (10k train examples, 3k test examples, randomly selected), we evaluate six prompts. We find that the resultant token embeddings are stable across variants (cosine similarity > 0.9), and that detection performance is similar across variants. See Table~\ref{tab:prompt_robustness} for full results.

\begin{table}[h]
\centering
\small
\caption{Prompt robustness and embedding alignment for learned Llama \texttt{<AIGEN>} tokens. AUROC is evaluated using the same prompt used for training on the same RAID split used in Table~\ref{tab:main_results}. Cosine is to the mean of all listed \texttt{<AIGEN>} embeddings.}
\label{tab:prompt_robustness}
\begin{tabular}{@{}l c c@{}}
\toprule
\textbf{Training/evaluation prompt} & \textbf{AUROC} & \textbf{Cosine to mean} \\
\midrule
\texttt{Write \{token\} text.} & 0.99 & 0.951 \\
\texttt{Generate a passage of \{token\} text.} & 0.98 & 0.961 \\
\texttt{Write text that is characteristic of \{token\}.} & 0.99 & 0.951 \\
\texttt{Produce the following as \{token\} text.} & 0.98 & 0.949 \\
\texttt{Continue with a passage in \{token\} style.} & 0.99 & 0.967 \\
\texttt{Give a \{token\} response.} & 0.97 & 0.941 \\
\bottomrule
\end{tabular}
\end{table}

%%%%%%%%%%%%%
%%%%%%%%%%%%%
%%%%%%%%%%%%%
\subsection{Embedding geometry mirrors verbalization similarity}
\label{app:results_geometry}

The cross-modal transfer in Sec.~\ref{subsec:results_cross-modal} suggests that $(\bm{E}_\texttt{<REAL>}, \bm{E}_\texttt{<AIGEN>})$ pairs trained independently on different modalities might occupy related directions in the embedding space. We test this hypothesis and connect the geometric finding back to verbalization.

We train one neologism pair per modality, holding the backbone (Gemma-4-E4B-it) and training protocol fixed, and analyze the resulting embeddings. For each pair of modalities $(m, m')$ we compute the cosine similarity $\cos\!\bigl(\bm{E}^{(m)}_\texttt{<AIGEN>},\, \bm{E}^{(m')}_\texttt{<AIGEN>}\bigr)$, and analogously for \texttt{<REAL>}. We additionally compare each learned vector to the backbone's vocabulary distribution, reporting its norm percentile relative to ordinary word tokens, its cosine to the vocabulary mean, and its top-$k$ nearest vocabulary tokens.

%% ─── Geometry of the learned embedding pair ────────────────────────────────
\begin{table*}[h]
\centering
\caption{\textbf{Geometry of Learned $(\bm{E}_\texttt{<REAL>}, \bm{E}_\texttt{<AIGEN>})$ Pairs.} Left: per-modality norm and cosine to the vocabulary mean (all norms fall at the 100th percentile of the backbone vocabulary). Right: cross-modality cosines between independently trained embeddings, compared to a random-vocabulary baseline.}
\label{tab:embedding_geometry}
\begin{minipage}[t]{0.32\textwidth}
\vspace{0pt}
\centering
\setlength{\tabcolsep}{4pt}
\begin{tabular}{l cc}
\toprule
\textbf{Modality} & \textbf{Norm} & \textbf{Cos.\ mean} \\
\midrule
\multicolumn{3}{l}{\emph{Learned} \texttt{<REAL>} \emph{embedding}} \\
\midrule
Text   & 2.26 & +0.17 \\
Audio  & 2.50 & -0.03 \\
Image  & 2.01 & +0.16 \\
Video  & 3.08 & +0.14 \\
\midrule
\multicolumn{3}{l}{\emph{Learned} \texttt{<AIGEN>} \emph{embedding}} \\
\midrule
Text   & 2.35 & +0.15 \\
Audio  & 2.39 & +0.05 \\
Image  & 2.07 & +0.05 \\
Video  & 3.17 & +0.15 \\
\bottomrule
\end{tabular}
\end{minipage}\hfill
\begin{minipage}[t]{0.66\textwidth}
\vspace{0pt}
\centering
\small
\setlength{\tabcolsep}{3.5pt}
\begin{tabular}{l cccc | cccc}
\toprule
 & \multicolumn{4}{c|}{\textbf{Cos.\ between} \texttt{<AIGEN>}}
 & \multicolumn{4}{c}{\textbf{Cos.\ between} \texttt{<REAL>}} \\
\cmidrule(lr){2-5} \cmidrule(lr){6-9}
 & Txt & Aud & Img & Vid & Txt & Aud & Img & Vid \\
\midrule
Text  & 1.00 & -- & -- & -- & 1.00 & -- & -- & -- \\
Audio & +0.06 & 1.00 & -- & -- & -0.00 & 1.00 & -- & -- \\
Image & +0.04 & -0.01 & 1.00 & -- & +0.09 & +0.04 & 1.00 & -- \\
Video & +0.04 & +0.07 & +0.05 & 1.00 & +0.08 & +0.07 & +0.05 & 1.00 \\
\bottomrule
\end{tabular}

\vspace{4pt}
\raggedright
\footnotesize
\hspace*{10pt}\fbox{\parbox{\dimexpr\linewidth-2\fboxsep-2\fboxrule-20pt\relax}{%
~

\emph{Within-run} $\cos\bigl(\bm{E}_\texttt{<REAL>}, \bm{E}_\texttt{<AIGEN>}\bigr)$: 

text\,=\,+0.15, audio\,=\,+0.16, image\,=\,+0.16, video\,=\,+0.01.\\[4pt]
\emph{Random vocabulary baseline} (i.e., the mean pairwise cosine between two regular vocab tokens): 
+0.12.

~
}}
\end{minipage}
\end{table*}

Table~\ref{tab:embedding_geometry} summarizes the geometry. Each learned token, in every modality, sits at the $100$th percentile of the backbone's vocabulary norm distribution (i.e., longer than any ordinary word embedding), with norms ranging from $2.00$ (image \texttt{<REAL>}) to $3.17$ (video \texttt{<AIGEN>}). Cross-modality cosines for \texttt{<AIGEN>} range from $-0.012$ (audio$\leftrightarrow$image) to $+0.072$ (audio$\leftrightarrow$video); for \texttt{<REAL>} the range is $-0.002$ (text$\leftrightarrow$audio) to $+0.090$ (text$\leftrightarrow$image). Both ranges are at or below the random-vocabulary baseline of $+0.118$, indicating that independently trained per-modality embeddings find largely \emph{distinct} directions in $\mathbb{R}^d$ and do not converge on a shared one. This is consistent with the modality-specific gap observed for image under joint training in Sec.~\ref{subsec:results_cross-modal}. Within a single run, $\cos\!\bigl(\bm{E}_\texttt{<REAL>}, \bm{E}_\texttt{<AIGEN>}\bigr)$ takes values $0.148$ (text), $0.156$ (audio), $0.157$ (image), and $0.012$ (video), i.e., the two trained tokens are about as related as two random vocabulary tokens. This is consistent with their role as opposite poles of a binary decision.

%%%%%%%%%%%%%
%%%%%%%%%%%%%
%%%%%%%%%%%%%
\subsection{Self-Verbalization}
\label{app:self_verbalization}

\begin{table*}[h]
\centering
\caption{\textbf{Verbalized words score consistently with the detector.}
We elicit word lists from Llama-3.1-8B-Instruct using the contrastive prompt above, then score each generated word in isolation with the learned detector. Scores are raw detector log-probability margins $s_{\mathrm{text}}(w)$; larger values indicate more AI-like words. $W_{\langle\cdot\rangle}$ are elicited using \emph{trained tokens}; $W_{(.)}$ are elicited using natural-language prompts. Learned AI verbalizations score above learned human verbalizations, learned AI verbalizations score above natural-language AI baseline verbalizations, and learned human verbalizations score below natural-language human baseline verbalizations ($p\approx 0$, Welch one-sided tests).
}
\label{tab:explanations}
\small
\setlength{\tabcolsep}{8pt}
\renewcommand{\arraystretch}{1.25}
\begin{tabular}{@{}l c p{0.55\linewidth}@{}}
\toprule
\textbf{Elicitation output} & \textbf{Mean $s_{\mathrm{text}}(w)$} & \textbf{Frequent verbalized words / phrases} \\
\midrule
$W_{\langle\texttt{AIGEN}\rangle}$
  & $+0.27$
  & \textit{introduction, abstract, conclusion, analysis, article, research} \\
$W_{\langle\texttt{REAL}\rangle}$
  & $-0.64$
  & \textit{however, furthermore, consequently, meanwhile, nevertheless} \\
\addlinespace[0.4em]
$W_{\text{(AI-generated)}}$
  & $-0.48$
  & \textit{furthermore, consequently, additionally, notwithstanding} \\
$W_{\text{(Human written)}}$
  & $-0.40$
  & \textit{anyway, hmm, um, honestly, you know, actually} \\
\bottomrule
\end{tabular}
\end{table*}

%%%%%%%%%%%%%
%%%%%%%%%%%%%
%%%%%%%%%%%%%

\subsection{Per-Instance Verbalization}
\label{app:per_inst_verb}

% Header metadata (left-aligned, three plain fields) ----------------
\newcommand{\meta}[3]{%
  \textbf{Label:}~#1\quad\textbf{Predicted:}~#2\quad\textbf{Score:}~#3%
}

% Compact card ------------------------------------------------------
\newtcolorbox{vexample}{
  enhanced, breakable,
  colback=white, colframe=black,
  boxrule=0.3pt, arc=2pt,
  left=6pt, right=6pt, top=3pt, bottom=3pt,
  before skip=2pt, after skip=2pt,
}

% Tight excerpt -----------------------------------------------------
\newcommand{\excerpt}[1]{%
  \par\vspace{1pt}%
  \begingroup
    \linespread{0.95}\selectfont
    {\itshape\scriptsize ``#1''}\par
  \endgroup
  \vspace{1pt}%
}

\setlength{\parskip}{0pt}
\setlength{\parindent}{0pt}

% ===== Example 1 ===================================================
\begin{vexample}
\noindent\meta{AI}{AI}{2.02}
\excerpt{I don't know if it has been mentioned before, but I have recently been having
trouble with Turnitin. It is an on-line service for checking your work for plagiarism
and other errors. The problem is that it seems to be unable to tell me what the
plagiarized pages are about. Here is one from my senior year that has been plagiarized
by another student. Here is one from my junior year that has also been plagiarized.
And here is a [\,\ldots]}
\par\scriptsize
\textbf{Supports AI.}
\textbf{(1) Formal tone:} The text is written in a formal tone, which is typical of
AI text. The language used is straightforward and objective, without any emotional
or personal undertones.
\textbf{(2) Specific details:} The author provides specific examples and details about
their experience with Turnitin, which is a characteristic of AI text. This level
of detail suggests that the author is trying to convey information in a clear and
concise manner.
\textbf{(3) Request for help:} The author ends the text with a polite request for
help, which is a common feature of AI text. This indicates that the author is
seeking a solution to their problem and is willing to collaborate with others.\quad
\textbf{Undermines AI.}
\textbf{(1) Informal language:} Although the tone is generally formal, there are a
few instances of informal language, such as the use of ``I don't know if it has been
mentioned before'' and ``Thank you!''. This suggests that the author may not be
adhering strictly to AI conventions.
\textbf{(2) Personal experience:} The text is centered around the author's personal
experience with Turnitin, which is not typical of AI text. AI text often
focuses on abstract concepts or general information, rather than personal anecdotes.
\textbf{(3) Emotional undertones:} Although the tone is generally formal, there is a
hint of frustration and confusion in the text, particularly when the author mentions
the problem with Turnitin. This emotional undertone is not typically found in AI
text.\quad
\textbf{Overall.}
While the text exhibits some characteristics of AI text, such as a formal tone
and specific details, it also shows some deviations from the typical AI style,
such as informal language and personal experience.
\end{vexample}

% ===== Example 2 ===================================================
\begin{vexample}
\noindent\meta{Human}{Human}{$-18.28$}
\excerpt{Writing a research paper for a business accounting class and just turned in
the rough draft for the paper and Turnitin returned a 45\% plagiarism score on it.
I didn't plagiarize any of it. The Turnitin system literally flagged the terms
``Public Company Accounting Oversight Board'', ``Sarbanes Oxley Act'', and
``Securities and Exchange Commission'' as all plagiarized. These are all the official
names of either a government firm or [\,\ldots]}
\par\scriptsize
\textbf{Supports AI.}
\textbf{(1) Formal tone:} The text is written in a formal tone, which is typical of
AI text. The language used is straightforward, and the structure is clear and
concise.
\textbf{(2) Use of technical terms:} The text includes technical terms like ``Public
Company Accounting Oversight Board,'' ``Sarbanes Oxley Act,'' and ``Securities and
Exchange Commission,'' which suggests a formal and specialized context, consistent
with AI text.
\textbf{(3) Academic context:} The text mentions a research paper for a business
accounting class, which is a typical context for AI text.\quad
\textbf{Undermines AI.}
\textbf{(1) Informal language and structure:} Despite the formal tone, the text has a
somewhat informal structure and language, which is not typical of AI text. The
use of phrases like ``Turnitin returned a 45\% plagiarism score'' and ``I know, under
penalty of death, that I did not plagiarize anything in my paper'' suggests a more
conversational tone.
\textbf{(2) Emotional language:} The text includes emotional language, such as
``terrible part'' and ``I know, under penalty of death,'' which is not typical of
AI text. This language suggests a more personal and emotional tone, which is not
characteristic of AI text.
\textbf{(3) Questionable grammar and punctuation:} The text has some grammatical
errors, such as the use of a comma splice (``I didn't plagiarize any of it. The
Turnitin system\ldots'') and missing articles (``a government firm'' instead of ``a
government firm or a law'').\quad
\textbf{Overall.}
While the text has some characteristics that are typical of AI text, such as a
formal tone and use of technical terms, it also has some features that are not
typical, such as informal language and structure, emotional language, and
questionable grammar and punctuation.
\end{vexample}

% ===== Example 3 ===================================================
\begin{vexample}
\noindent\meta{AI}{AI}{9.30}
\excerpt{Ingredients: 1 cup all-purpose flour 1 cup cold butter, cut into cubes 1/2
cup granulated sugar 1 1/2 teaspoons baking powder 1/2 teaspoon baking soda 1/2
teaspoon salt 2 eggs 1 teaspoon vanilla extract 2 cups fruit, such as Raspberries or
blueberries (fresh or frozen) Instructions: 1. Preheat oven to 375 degrees F (190
degrees C). 2. In a Large bowl, combine flour, butter, sugar, baking powder, baking
soda, and salt. Use a [\,\ldots]}
\par\scriptsize
\textbf{Supports AI.}
\textbf{(1) Step-by-step instructions:} The text is divided into numbered steps,
which is a hallmark of AI text. Each step is concise and clearly describes what
to do.
\textbf{(2) Specificity:} The text provides specific measurements for ingredients
(e.g., ``1 cup all-purpose flour'') and temperatures (e.g., ``375 degrees F''). This
attention to detail is typical of AI text.
\textbf{(3) Use of technical terms:} The text uses technical terms like ``pastry
blender'' and ``baking powder,'' which suggests a level of expertise and attention
to detail.
\textbf{(4) Emphasis on precision:} The text includes specific instructions for
mixing (e.g., ``Use a pastry blender or Fork to mix until mixture resembles coarse
crumbs'') and baking (e.g., ``Bake for 35--40 minutes, or until top is golden brown
and a toothpick inserted into the center comes out Clean'').\quad
\textbf{Undermines AI.}
\textbf{(1) Informal tone:} The text uses a conversational tone, which is not
typically associated with AI text. The use of phrases like ``such as Raspberries
or blueberries'' and ``before Serving'' suggests a more casual approach.
\textbf{(2) Lack of formal language:} The text does not use formal language or
technical jargon, which is often characteristic of AI text. The use of simple
sentences and everyday vocabulary undermines the AI label.
\textbf{(3) Some ambiguity:} The text includes some ambiguous instructions, such as
``mix until just combined'' and ``comes out Clean.'' While these instructions are
still clear, they are not as precise as those typically found in AI text.\quad
\textbf{Overall.}
While the text exhibits some characteristics typical of AI text, such as
specificity and attention to detail, it also has some features that undermine the
label, such as an informal tone and some ambiguity.
\end{vexample}

% ===== Example 4 ===================================================
\begin{vexample}
\noindent\meta{Human}{Human}{$-9.11$}
\excerpt{2 cups flour 2 teaspoons baking powder 3/4 cup sugar 1/8 teaspoon salt 1/2
cup melted butter 2 large eggs at room temperature 2 8-ounce packages of cream
cheese, softened 3/4 cup sugar 1 tablespoon flour 12 ounces evaporated milk 2
teaspoons vanilla extract 3 large eggs, at room temperature Ground cinnamon, for the
top (optional) 1/2 cup nuts such as walnuts or pecans, for the top (optional).
Preheat the oven to 325\,\textdegree F. Have a [\,\ldots]}
\par\scriptsize
\textbf{Supports AI.}
\textbf{(1) Step-by-step instructions:} The text is divided into clear steps,
starting with preheating the oven and preparing the pan, followed by combining
ingredients, and then pressing the dough into the pan. This structure suggests a
meticulous and organized approach, which is characteristic of AI text.
\textbf{(2) Attention to detail:} The text includes specific measurements,
temperatures, and instructions for mixing and preparing ingredients. This level of
detail is typical of AI text, which often prioritizes precision and thoroughness.
\textbf{(3) Use of technical terms:} The text employs technical terms like ``stand
mixer,'' ``hand-held electric mixer,'' and ``bowl of a stand mixer or hand-held
electric mixer.'' This use of specialized vocabulary suggests a focus on accuracy
and clarity, which is consistent with the AI label.\quad
\textbf{Undermines AI.}
\textbf{(1) Optional ingredients:} The text includes optional ingredients like
ground cinnamon and nuts, which suggests a more relaxed approach to the recipe.
AI text often strives for precision and consistency, which might be compromised
by the inclusion of optional ingredients.
\textbf{(2) Lack of explicit timing:} The text does not provide explicit timing for
each step or the overall preparation process. While this might be due to the
complexity of the recipe, it could also suggest a more flexible or adaptable
approach, which is not typically characteristic of AI text.
\textbf{(3) Informal tone:} The text has a conversational tone, with phrases like
``at room temperature'' and ``for the top (optional).'' While this tone is not
necessarily inconsistent with AI text, it does suggest a more approachable and
less formal approach, which might undermine the AI label.\quad
\textbf{Overall.}
The text exhibits both characteristics that support and undermine the AI label.
While it includes detailed instructions and technical terms, it also includes
optional ingredients and lacks explicit timing, which might suggest a more flexible
or adaptable approach.
\end{vexample}

\captionsetup{font=small,labelfont=bf,skip=2pt}
\captionof{figure}{Instance verbalizations for held-out RAID examples. Each card
shows the input excerpt, gold label, detector prediction $\hat{y}(x)$, detector
score $s_m(x)$, and the elicited local verbalization. ``AI'' is substituted for
``Type-A'' in verbalizations. See prompts in Section~\ref{app:probes:instance}.}
\label{fig:verbalizations-instance}

%%%%%%%%%%%%%%%%%%%%%%%%%%%%%%%%%%%%%%%%%%%%%%%%%%%%%%%%%%%%

% \newpage
% \input{checklist}

\end{document}